%% file: main.tex
\documentclass[10pt,twocolumn,letterpaper]{article}

\usepackage{wacv}                         

\input{preamble}

\definecolor{wacvblue}{rgb}{0.21,0.49,0.74}
\usepackage[pagebackref,breaklinks,colorlinks,allcolors=wacvblue]{hyperref}

\usepackage[capitalize,noabbrev]{cleveref}

\def\confName{WACV}
\def\confYear{2027}

\title{Learning Layer-Specific Ternary Thresholds via Hypernetwork Meta-Optimization}

\author{Cornelius Maroa Masese\\
Vociply LTD\\
{\tt\small corneliusmarwa583@gmail.com}
\and
Ali Hussein\\
Alveus Labs\\
{\tt\small alizawahry1@gmail.com}
\and
Ashery Mbilinyi\\
University of Victoria\\
{\tt\small ashery@uvic.ca}
}

\begin{document}
\maketitle

\input{sec/0_abstract}

\input{sec/1_intro}

\input{sec/2_related}
\input{sec/3_method}
\input{sec/4_experiments}
\input{sec/5_conclusion}

{
    \small
    \bibliographystyle{plainnat}
    \bibliography{references}
}

\end{document}

%% file: preamble.tex
\usepackage{amsfonts}
\usepackage{amsthm}
\usepackage{nicefrac}

\usepackage{algorithm}
\usepackage{algpseudocode}

\usepackage{multirow}
\usepackage{array}

\usepackage{microtype}

\usepackage{tikz}
\usetikzlibrary{patterns}

\definecolor{baracc}{RGB}{255,127,14}   
\definecolor{barblue}{RGB}{31,119,180}  

\definecolor{distearly}{RGB}{31,119,180}  
\definecolor{distdeep}{RGB}{230,97,0}     
\definecolor{threshbad}{RGB}{202,0,32}    

\usepackage{placeins}

\usepackage{url}

\makeatletter
\def\abstract{%
   \iftoggle{wacvpagenumbers}{}{%
     \thispagestyle{empty}
   }
   \centerline{\large\bf Abstract}%
   \vspace*{7pt}\noindent%
   \it\ignorespaces%
}
\makeatother

%% file: sec/0_abstract.tex
\begin{abstract}

Ternary quantization restricts weights to $\{-1, 0, +1\}$, achieving up to $16\times$
theoretical memory reduction, but its effectiveness hinges on choosing appropriate
thresholds, a choice complicated by the orders-of-magnitude variation in per-layer
weight distributions, gradient scales, and activation sparsity found in modern
neural network architectures. A single static threshold is too aggressive for concentrated-weight layers and too conservative for diffuse ones, a tension that grows with architectural heterogeneity, as our experiments confirm. We address this by learning layer-specific
thresholds adaptively. Our learned adaptive quantization policy is implemented as a
compact $4{,}610$-parameter hypernetwork that maps real-time per-layer activation and
gradient statistics to asymmetric, layer-specific ternary thresholds. Training stability
is achieved via a temperature-controlled differentiable quantizer that maintains smooth
gradient flow, with the overall pipeline trained via bilevel meta-optimization decoupling
weight adaptation from threshold-policy learning. On CIFAR-10, CIFAR-100, and ImageNet,
our method achieves up to 93.9\%, 72.4\%, and 78.3\% top-1 classification accuracy under
these strict constraints, outperforming all evaluated ternary quantization-aware training
baselines. Gains over the strongest baseline, Learned Step Size Quantization (LSQ), range
from $+3.7\%$ on uniform CNNs to $+4.9\%$ on ConvNeXt and $+4.8\%$ on Transformer
architectures, compressing the ternary-to-full-precision accuracy gap by
$3$--$4\times$. These gains come at modest cost: the hypernetwork adds less than 0.3\% to parameter count and $1.06$--$1.10\times$ memory overhead, with roughly 30\% additional training
time per epoch, reducible to approximately half with fewer inner-loop steps and minimal
accuracy loss. Given the magnitude of the accuracy gains relative to this overhead, our
method offers a favorable accuracy-efficiency tradeoff for ternary deployment.
\end{abstract}

%% file: sec/1_intro.tex
\section{Introduction}
\label{sec:intro}
Deploying modern vision models on resource-constrained hardware, such as microcontrollers
in wearable health monitors, edge chips in autonomous drones, and low-power sensors in
industrial IoT systems, demands extreme compression: these devices have a fraction of the
memory and compute of server-grade GPUs, yet must run inference in real time. Ternary
quantization targets this regime. Constraining weights to $\{-1,0,+1\}$ removes
floating-point multiplications and yields up to $16\times$ less weight storage than 32-bit
floating point (2 bits per ternary weight)~\cite{li2016ternary}, one of the most aggressive
compression settings available under strict resource budgets.

Despite these advantages, one obstacle limits most existing ternary
quantization-aware training (QAT) methods: modern architectures are heterogeneous.
Weight magnitudes, gradient scales, and activation sparsity vary by orders of magnitude
across layers; early convolutional filters, bottleneck projections, depthwise separable
convolutions, self-attention weight matrices, and feed-forward expansions occupy entirely
different distributional regimes~\cite{he2016deep,dosovitskiy2021image}. Compounding
this, per-layer weight distributions \emph{shift throughout training}, so any threshold
that is appropriate at epoch~10 is suboptimal at epoch~100. Most existing ternary QAT
methods set thresholds either as a fixed global hyperparameter or via simple per-layer
heuristics (e.g., a fixed fraction of the mean weight magnitude) and hold them fixed
across training epochs, leaving both per-layer distributional differences and
training-time distributional shift largely unaddressed~\cite{li2016ternary,zhu2017trained,rtn2020,metaquant2019,
esser2020learned,chen2021fatnn}.

A fixed global threshold creates what we call the \emph{quantization compromise
paradox}. When per-layer optimal thresholds differ, no single global value is optimal for
all layers: any choice collapses too many weights to zero in concentrated layers and
underuses ternary capacity in diffuse ones, incurring an accuracy loss relative to
per-layer-optimal thresholds. We hypothesize that this loss is positive whenever layers
differ and grows with both the spread of per-layer optimal thresholds and the degree of
architectural heterogeneity. The data follow this pattern (\cref{tab:imagenet_all}). On
ResNet-18, static methods fall 8.3\% below full precision on ImageNet (61.8\% vs.\
70.1\%). On ConvNeXt, where layer heterogeneity is more pronounced, the gap widens to
14.9\%. On Transformer backbones, interleaved attention, projection, and feed-forward
layers create the most varied weight regimes and the largest gap, as the compromise
paradox predicts. Because the gap scales with per-layer distributional spread, which is
measurable at runtime from activation and gradient statistics, we propose a compact
$4{,}610$-parameter hypernetwork that reads these statistics and generates asymmetric,
layer-specific ternary thresholds online. It is trained by bilevel meta-optimization with
a differentiable soft quantizer $Q_{\text{soft}}$, which keeps gradients smooth through
the discontinuous quantization boundaries and decouples weight adaptation from
threshold-policy learning. The module is backbone-agnostic: a single hypernetwork serves
ResNets, MobileNet, ConvNeXt, and Vision Transformers without per-architecture tuning.
Our contributions are summarized as follows:

\begin{itemize}
  \item
    We identify and empirically characterize the \emph{quantization compromise paradox}:
    the suboptimality of a static global threshold, evidenced by accuracy gaps
    that tend to increase with architectural heterogeneity across six evaluated
    backbones.
  \item 
    We propose a compact $4{,}610$-parameter hypernetwork that maps real-time per-layer
    activation and gradient statistics to asymmetric, layer-specific ternary thresholds
    via bilevel meta-optimization with differentiable soft quantization, generalizing across layer types without architecture-specific tuning.
  \item
    We evaluate the method on six backbones across CIFAR-10, CIFAR-100, and ImageNet,
    where it reaches the highest accuracy among the evaluated ternary QAT methods: gains of
    $+3.7\%$ on uniform CNNs, $+4.9\%$ on ConvNeXt, and $+4.8\%$ on Transformers over the
    strongest baseline, narrowing the ternary-to-full-precision accuracy gap by $3$--$4\times$.
\end{itemize}

%% file: sec/2_related.tex
\section{Related Work}
\label{sec:related}

\subsection{Ternary and Binary Quantization}
Ternary quantization is among the most aggressive weight-compression strategies
compatible with practical hardware. Early work established
the viability of extreme quantization: TWN~\cite{li2016ternary} introduced symmetric
threshold-based ternarization with a per-layer scaling factor, and
TTQ~\cite{zhu2017trained} learned asymmetric positive and negative scale factors via
backpropagation. Subsequent methods refined these ideas with improved QAT
procedures~\cite{mellempudi2017ternary,chen2021fatnn,xu2020soft}. Despite these advances,
these methods share a design choice that our approach revisits: although several set
per-layer scaling factors, the ternarization thresholds themselves are typically fixed
before or early in training (as a global hyperparameter or a fixed per-layer heuristic)
rather than adapted from real-time per-layer statistics as training proceeds. Ternary
constraints are now used at scale, as in BitNet~\cite{wang2023bitnet} and its 1.58-bit
successor~\cite{ma2024era}. These methods, however, train from scratch under ternary
constraints on homogeneous architectures; they do not adapt thresholds across
heterogeneous layers in existing pretrained architectures, which is the gap our method
targets.

\subsection{Differentiable Quantization}
A central challenge in all quantization methods is that discrete operations block
gradient flow, requiring surrogate estimators for backpropagation. The straight-through
estimator (STE)~\cite{bengio2013estimating} is the dominant approach, treating the hard
step as an identity in the backward pass; it is effective in standard single-level
QAT, but its constant-gradient approximation can accumulate error when composed across
multiple optimization steps. LSQ~\cite{esser2020learned} addresses this by jointly
optimizing per-layer step sizes with network weights using exact differentiable gradients,
achieving strong multi-bit results; soft ternary relaxations~\cite{xu2020soft} take a
similar approach with sigmoid-based approximations. Our temperature-controlled soft quantizer $Q_{\text{soft}}$ follows this tradition,
but serves a distinct role: the meta-gradient must backpropagate through the
quantizer across $K$ unrolled inner steps, making exact differentiability a hard
requirement that STE cannot satisfy in this setting. Reference~\cite{xu2020soft}
also uses a sigmoid-based soft relaxation for ternary quantization, but learns a
single global threshold jointly with network weights in a standard single-level
objective. Our method differs in two respects: the hypernetwork generates per-layer
asymmetric threshold pairs rather than a shared global value, and those thresholds
are conditioned on real-time per-layer activation and gradient statistics trained in
an explicit outer loop on held-out data, making the policy dynamic throughout
training rather than fixed after convergence.

\subsection{Architectural Heterogeneity and Mixed-Precision Quantization}
The cost of a static threshold assumption has increased as architecture design has
evolved. Whereas early networks consisted of relatively uniform convolutional layers,
modern architectures such as MobileNet~\cite{howard2017mobilenets},
ConvNeXt~\cite{liu2022convnext}, ViT~\cite{dosovitskiy2021image}, and Swin
Transformers~\cite{liu2021swin} interleave qualitatively different layer types:
self-attention matrices, projection heads, and feed-forward expansion
layers~\cite{vaswani2017attention} in Transformers, and depthwise separable
convolutions~\cite{howard2017mobilenets,sandler2018mobilenetv2} in MobileNet, each
occupying a distinct distributional regime. A threshold suited to one layer type
is typically suboptimal for others, and this mismatch tends to worsen as architectures
grow more heterogeneous. Mixed-precision methods such as HAQ~\cite{wang2019haq} and
DARTS-Q~\cite{wu2018mixed} address inter-layer heterogeneity by assigning different
bit-widths to different layers, and HAWQ-V2~\cite{dong2020hawq} uses second-order
Hessian information to measure per-layer sensitivity and guide those assignments. These
approaches are complementary to ours: they vary \emph{bit-width} across layers while
keeping thresholds fixed, whereas we fix precision at strict ternary and instead adapt
\emph{where the threshold is placed} for each layer at each training step, a distinct,
orthogonal axis of per-layer adaptation that mixed-precision methods do not address.

\subsection{Hypernetworks and Bilevel Meta-Optimization}
Our method combines three lines of prior work in a configuration that, to our knowledge,
has not been reported previously. HyperNetworks~\cite{ha2017hypernetworks} use a compact
auxiliary network to generate the parameters of a larger model; applied to quantization,
hypernetwork-style approaches have explored adaptive thresholds or
scales~\cite{ghnqat2023}, but conditioned on static architectural descriptors rather than
real-time per-layer statistics, and therefore cannot respond to distributional shift
during training. The key distinction in our hypernetwork is that its input (per-layer
activation mean, standard deviation, gradient magnitude, and sparsity) is recomputed at
every outer step from the current activation state, making the threshold policy fully
dynamic rather than fixed at initialization.

For the bilevel optimization component, Self-Tuning
Networks~\cite{mackay2019selftuning} provide the closest structural precedent: a
hypernetwork produces task-specific hyperparameters via an inner loop over training data
and an outer loop over held-out validation data, exactly the separation our framework
adopts. The distinction is in what the hypernetwork generates: STN targets
general-purpose hyperparameters, whereas ours produces per-layer asymmetric threshold
pairs conditioned on each layer's current activation statistics. MAML~\cite{finn2017model}
and its first-order variant~\cite{nichol2018first} establish the theoretical basis for
approximating the bilevel meta-gradient by omitting second-order terms, reducing memory
cost at the price of a negligible error at small step sizes; we adopt this approximation
for the same reason.

\subsection{Meta-Learning for Quantization}
Among meta-learning approaches applied specifically to quantization,
MetaQuant~\cite{metaquant2019} is the most closely related: it trains an auxiliary
meta network that maps the gradient with respect to the quantized weights into an update
for the latent full-precision weights, learning a surrogate for the non-differentiable
quantizer's backward pass. The meta network is trained jointly with the quantized
network in a single level, so what is meta-learned is the gradient path, not a policy
validated on held-out data. Our method differs on both counts: we learn a threshold
policy mapping per-layer activation and gradient statistics to per-layer thresholds, and
we train it in an explicit outer loop on data withheld from weight adaptation, so the
policy is refined continuously as weight distributions evolve throughout training. Post-training
quantization methods, by contrast, are outside the scope of this comparison:
GPTQ~\cite{frantar2022gptq}, AWQ~\cite{lin2023awq},
SmoothQuant~\cite{xiao2023smoothquant}, FQ-ViT~\cite{lin2022fqvit}, and
HAWQ-V2~\cite{dong2020hawq} calibrate thresholds from a fixed pre-trained model rather
than adapting them throughout training, and target 4-/8-bit precision rather than
strict ternary weights.

%% file: sec/3_method.tex
\section{Method}
\label{sec:method}

Our approach resolves the quantization compromise paradox by learning a compact
hypernetwork that reads each layer's statistics and predicts a layer-specific pair of
asymmetric thresholds, trained via bilevel optimization so the policy generalizes rather
than overfitting to the current weight state. \cref{fig:compromise_paradox} illustrates
the contrast between a static global threshold and our adaptive per-layer approach.


\input{sec/fig_paradox}

\subsection{Per-Layer Threshold Adaptation via Hypernetwork}

For each layer $l$, we compute a four-element descriptor
$\mathbf{s}^{(l)} = [\mu^{(l)}, \sigma^{(l)}, \gamma^{(l)}, \rho^{(l)}]$ capturing
activation mean, standard deviation, gradient magnitude, and sparsity. These four statistics provide
a compact characterization of each layer's quantization state: mean captures
distributional shift; $\sigma^{(l)}$ is the primary inter-layer discriminator; gradient
magnitude identifies layers undergoing rapid change where aggressive thresholds would
destabilize training; and sparsity tracks near-zero inputs.

A compact MLP with two hidden layers of width 64 (dimensions $4 \to 64 \to 64 \to 2$,
ReLU activations, sigmoid output; $4{,}610$ parameters total) serves as the hypernetwork
$h(\cdot\,;\boldsymbol{\phi})$, where $\boldsymbol{\phi}$ denotes its learnable
parameters. Given the per-layer statistics $\mathbf{s}^{(l)}$, the hypernetwork produces
an asymmetric threshold pair for each layer $l$:
\begin{equation}
  \boldsymbol{\tau}^{(l)} = h(\mathbf{s}^{(l)}; \boldsymbol{\phi})
  = [\tau^{(l)-},\; \tau^{(l)+}],
  \label{eq:hypernetwork}
\end{equation}
where $\tau^{(l)-}$ and $\tau^{(l)+}$ are the negative and positive ternary thresholds
for layer $l$, respectively. Both outputs pass through a sign-constrained sigmoid,
$\tau^{(l)+} = \sigma(a) \in (0,1)$ and $\tau^{(l)-} = -\sigma(b) \in (-1,0)$, expressed
in units of the layer's weight standard deviation. This keeps both thresholds inside the
valid weight range and guarantees that every layer retains a positive, a zero and a
negative region, which an unconstrained output could collapse. The vector $\boldsymbol{\phi}$ is
\textbf{shared across all layers}: the same $4{,}610$-parameter module is applied once
per layer using only that layer's statistics as input, with no architecture-specific
features, making it backbone-agnostic and transferable across ResNets, MobileNet,
ConvNeXt, and Vision Transformers without modification. The shared design outperforms
the most direct alternative, treating the $2L$ threshold values (one $\tau^{(l)-}$ and
one $\tau^{(l)+}$ per layer, where $L$ is the total number of layers) as free SGD
parameters (\emph{per-layer trainable thresholds}), for two reasons.

First, the per-layer baseline treats every layer
independently, so two layers with nearly identical distributions may converge to very
different thresholds due to gradient noise. Second, each free parameter receives
gradients from only one layer per step, while the shared hypernetwork concentrates
gradients from all $L$ layers into the same $4{,}610$ parameters, yielding a denser and
more consistent learning signal that improves threshold stability across architectures.

\subsection{Bilevel Optimization}

We find that optimizing the hypernetwork jointly with network weights in a standard
single-level procedure underperforms: the hypernetwork tends to overfit the current weight
state rather than learning a stable threshold policy that generalizes across training. We instead
formulate training as a bilevel problem where the inner loop adapts network weights
$\boldsymbol{\theta}$ for a fixed threshold policy and the outer loop updates
$\boldsymbol{\phi}$ based on how well those adapted weights generalize.

The outer loop optimizes the hypernetwork parameters $\boldsymbol{\phi}$ to minimize
the task loss on held-out validation data, regularized to promote smooth and consistent
threshold predictions across layers:
\begin{equation}
  \boldsymbol{\phi}^{*} = \arg\min_{\boldsymbol{\phi}} \;
  \mathcal{L}_{\text{val}}\!\left(\boldsymbol{\theta}^{*}(\boldsymbol{\phi})\right)
  + \lambda_1 \mathcal{R}_{\text{smooth}}(\boldsymbol{\phi})
  + \lambda_2 \mathcal{R}_{\text{consistency}}(\boldsymbol{\phi}),
  \label{eq:outer}
\end{equation}
where $\lambda_1$ and $\lambda_2$ are regularization coefficients, and
$\boldsymbol{\theta}^{*}(\boldsymbol{\phi})$ is the solution to the inner loop problem:
\begin{equation}
  \boldsymbol{\theta}^{*}(\boldsymbol{\phi}) = \arg\min_{\boldsymbol{\theta}} \;
  \mathcal{L}_{\text{train}}\!\left(Q_{\text{soft}}\!\left(
  \boldsymbol{\theta},\, \boldsymbol{\tau}(\boldsymbol{\phi}),\, T\right)\right),
  \label{eq:inner}
\end{equation}
where $\boldsymbol{\theta}$ denotes the network weights, $\boldsymbol{\tau}(\boldsymbol{\phi})
= \{[\tau^{(l)-}, \tau^{(l)+}]\}_{l=1}^{L}$ are the layer-specific thresholds generated
by the hypernetwork via \cref{eq:hypernetwork}, $T$ is the temperature parameter of the
soft quantizer $Q_{\text{soft}}$, and $\mathcal{L}_{\text{train}}$ and
$\mathcal{L}_{\text{val}}$ denote the training and validation losses on disjoint data
splits respectively.

The two regularizers serve distinct roles:
$\mathcal{R}_{\text{smooth}} = \sum_l \|\boldsymbol{\tau}^{(l)}\|_2^2$
prevents saturation of the soft quantizer $Q_{\text{soft}}$ by discouraging extreme
threshold values, and
$\mathcal{R}_{\text{consistency}} = \sum_l \|\boldsymbol{\tau}^{(l+1)} -
\boldsymbol{\tau}^{(l)}\|_2^2$ suppresses hypernetwork noise between adjacent layers
without assuming they share optimal thresholds, allowing genuine distributional
differences to be preserved while penalizing erratic threshold fluctuations.

To ensure the meta-gradient measures generalization rather than training-set fit, the
inner and outer loops operate on disjoint data~\cite{finn2017model}: if both loops
shared the same data, the hypernetwork would learn thresholds that help the network
memorize the training set rather than generalize, which defeats the purpose of the outer
loop. The majority of data is assigned to weight adaptation via
$\mathcal{L}_{\text{train}}$, with a small held-out portion reserved exclusively for
policy updates via $\mathcal{L}_{\text{val}}$. The asymmetry reflects the relative costs
of the two objectives: weight adaptation requires more data to converge stably, while
the policy update requires only enough held-out data to provide an unbiased
generalization signal.

\subsection{Soft Quantizer and Temperature Annealing}

Hard ternary thresholding has zero gradient almost everywhere, blocking the bilevel
gradient path to $\boldsymbol{\phi}$. The STE is not viable here: composed across $K$ unrolled
inner steps, its constant-gradient approximation degrades the meta-signal reaching
$\boldsymbol{\phi}$, making exact differentiability a hard requirement in the bilevel
setting. We instead use a temperature-controlled soft relaxation that provides exact
gradients and recovers the hard quantizer as $T \to 0$:
\begin{equation}
  Q_{\text{soft}}\!\left(\boldsymbol{\theta}, \boldsymbol{\tau}^{(l)}, T\right) =
  \sigma\!\left(\tfrac{\theta - \tau^{(l)-}}{T}\right)
  + \sigma\!\left(\tfrac{\theta - \tau^{(l)+}}{T}\right) - 1,
  \label{eq:soft_quant}
\end{equation}
where $\theta \in \boldsymbol{\theta}$ is a scalar weight value, $\tau^{(l)-}$ and
$\tau^{(l)+}$ are the layer-specific negative and positive thresholds from
\cref{eq:hypernetwork}, $T > 0$ is the temperature parameter, and $\sigma(\cdot)$
denotes the sigmoid function. The temperature follows an exponential schedule in the
training progress $p \in [0,1]$, $T(p) = T_0 \exp(-5p)$ with $T_0 = 5.0$ floored at
$T_{\min} = 0.05$, which yields three phases: continuous learning (first fifth of
training), gradual discretization (next two fifths), and near-discrete fine-tuning
(final two fifths). By starting at high temperature and annealing gradually, the hypernetwork can explore
threshold space freely in early training before committing to near-discrete decisions,
mirroring the curriculum used in differentiable architecture
search~\cite{liu2019darts}. The inner loop runs for $K{=}5$ gradient steps per outer
update, balancing approximation quality against computational overhead. We approximate
the meta-gradient via first-order unrolling~\cite{domke2012generic,finn2017model},
reducing memory to $O(K{\cdot}|\boldsymbol{\theta}|)$ with small gradient error at
our learning rate in our experiments.

%% file: sec/fig_paradox.tex
\def\diffusepdf{exp(-(\x*\x)/(2*1.21))/(1.1*2.5066283)}   
\def\concpdf{exp(-(\x*\x)/(2*0.0784))/(0.28*2.5066283)}   
\providecommand{\figaxes}{%
  \draw[thin] (-3,0) -- (3.15,0);                 
  \draw[thin] (-3,0) -- (-3,1.6);                 
  \foreach \xt in {-2,-1,0,1,2}{
    \draw[thin] (\xt,0) -- (\xt,-0.04);
    \node[below, font=\scriptsize] at (\xt,-0.05) {\xt};}
  \foreach \yt/\yl in {0/0, 0.5/0.5, 1/1, 1.5/1.5}{
    \draw[thin] (-3,\yt) -- (-3.08,\yt);
    \node[left, font=\scriptsize] at (-3.1,\yt) {\yl};}
  \node[font=\small, below] at (0,-0.26) {Weight value};
  \node[font=\small, rotate=90] at (-3.7,0.8) {Density};
}

\providecommand{\figcurves}{%
  \draw[distearly, thick] plot[domain=-3:3, samples=160, variable=\x] (\x,{\diffusepdf});
  \draw[distdeep,  thick] plot[domain=-3:3, samples=220, variable=\x] (\x,{\concpdf});
}

\begin{figure*}[t]
\centering
\resizebox{0.66\textwidth}{!}{%
\begin{tikzpicture}[x=0.85cm, y=2.4cm, >=stealth, line join=round]

\begin{scope}
  \node[font=\bfseries\small] at (0,1.86) {Static global $\tau$ (compromise)};
  \fill[pattern=north west lines, pattern color=distearly!70]
    plot[domain=0.55:1.6, samples=60, variable=\x] (\x,{\diffusepdf})
    -- (1.6,0) -- (0.55,0) -- cycle;
  \fill[pattern=north west lines, pattern color=distearly!70]
    plot[domain=-1.6:-0.55, samples=60, variable=\x] (\x,{\diffusepdf})
    -- (-0.55,0) -- (-1.6,0) -- cycle;
  \fill[pattern=north east lines, pattern color=distdeep!85]
    plot[domain=-0.55:0.55, samples=80, variable=\x] (\x,{\concpdf})
    -- (0.55,0) -- (-0.55,0) -- cycle;

  \figaxes
  \figcurves

  \draw[threshbad, densely dashed, thick] (-0.55,0) -- (-0.55,1.5);
  \draw[threshbad, densely dashed, thick] ( 0.55,0) -- ( 0.55,1.5);
  \node[font=\scriptsize, above, threshbad] at (0,1.5) {$\pm\tau$};

  \node[font=\scriptsize, align=center, distdeep] at (1.75,1.18) {over-\\pruned};
  \draw[->, thin, distdeep] (1.15,1.0) -- (0.3,0.7);
  \node[font=\scriptsize, align=center, distearly] at (-2.2,0.95) {under-\\compressed};
  \draw[->, thin, distearly] (-1.55,0.62) -- (-1.0,0.18);
\end{scope}

\begin{scope}[shift={(8,0)}]
  \node[font=\bfseries\small] at (0,1.86) {Adaptive per-layer $\tau$ (ours)};

  \figaxes
  \figcurves

  \draw[distearly, densely dashed, thick] (-1.5,0) -- (-1.5,1.5);
  \draw[distearly, densely dashed, thick] ( 1.6,0) -- ( 1.6,1.5);
  \node[font=\scriptsize, distearly, above] at (-1.5,1.5) {$\tau^{-}_{\text{early}}$};
  \node[font=\scriptsize, distearly, above] at ( 1.6,1.5) {$\tau^{+}_{\text{early}}$};

  \draw[distdeep, densely dashed, thick] (-0.2,0) -- (-0.2,1.5);
  \draw[distdeep, densely dashed, thick] ( 0.22,0) -- ( 0.22,1.5);
  \node[font=\scriptsize, distdeep, above] at (-0.55,1.5) {$\tau^{-}_{\text{deep}}$};
  \node[font=\scriptsize, distdeep, above] at ( 0.58,1.5) {$\tau^{+}_{\text{deep}}$};
\end{scope}

\end{tikzpicture}%
}

\vspace{2pt}
{\footnotesize
\tikz[baseline=-0.6ex]{\draw[distearly, thick] (0,0) -- (0.55,0);}~Layer 2 (early, diffuse)\quad
\tikz[baseline=-0.6ex]{\draw[distdeep, thick]  (0,0) -- (0.55,0);}~Layer 48 (deep, concentrated)\quad
\tikz[baseline=-0.6ex]{\draw[threshbad, densely dashed, thick] (0,0) -- (0.55,0);}~Threshold $\tau^{\pm}$
}

\caption{The quantization compromise paradox. \textbf{Left:} A static global threshold
simultaneously over-prunes concentrated-weight layers and under-compresses diffuse ones,
incurring unavoidable accuracy loss. \textbf{Right:} Our hypernetwork generates
asymmetric, layer-specific thresholds $\tau^{(l)-}$ and $\tau^{(l)+}$ that adapt to each
layer's weight distribution, eliminating this compromise.}
\label{fig:compromise_paradox}
\end{figure*}
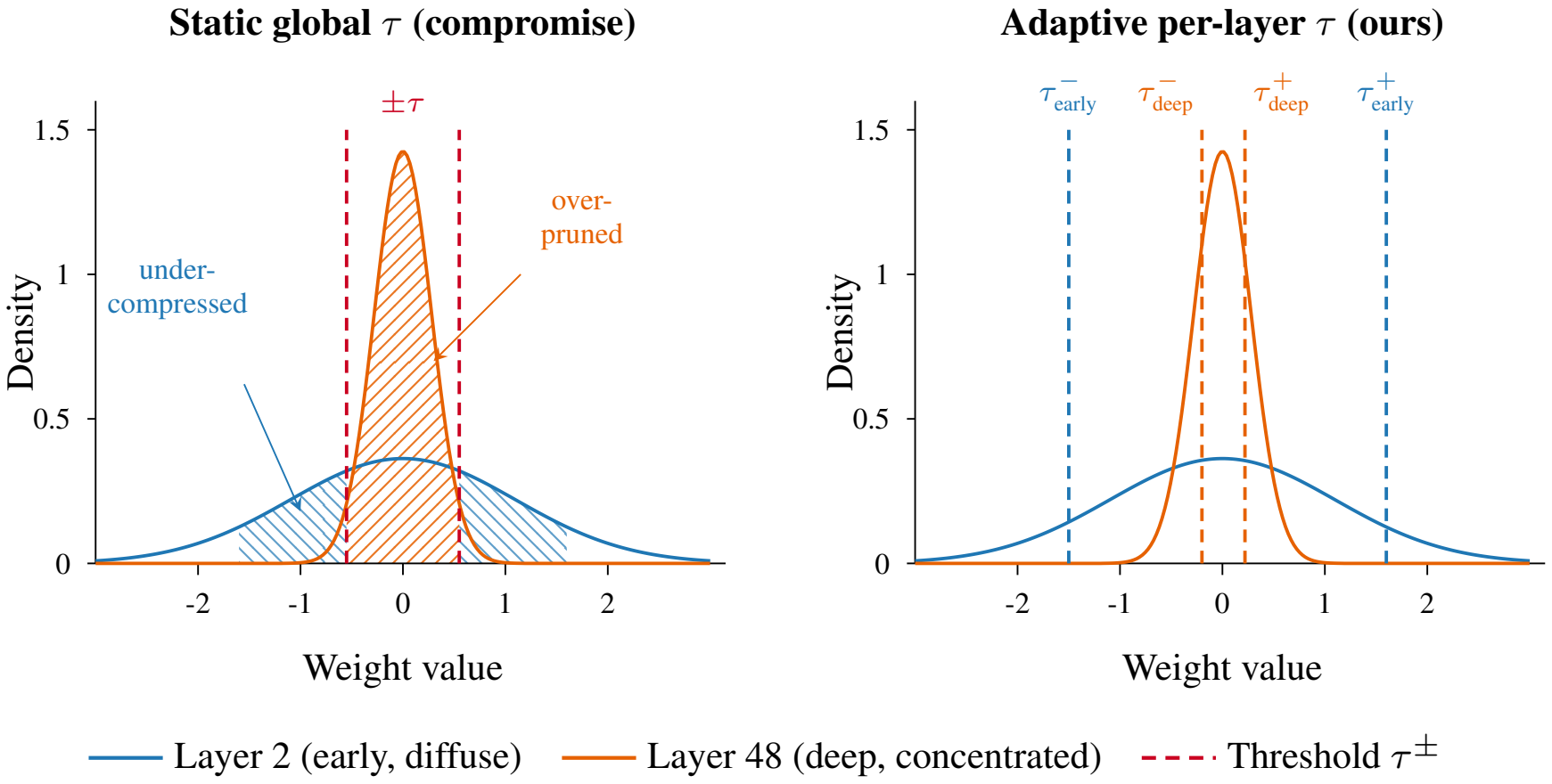

%% file: sec/4_experiments.tex
\section{Experiments}
\label{sec:experiments}

Our central hypothesis is that accuracy gains scale with inter-layer
distributional spread: larger improvements on architecturally heterogeneous backbones
and smaller ones on uniform stacks. Testing this directly requires a benchmark spanning
the full heterogeneity range, a consistent evaluation protocol that makes cross-method
comparisons fair, and baselines representing the state of the art in the strict ternary
regime.

We evaluate on CIFAR-10 and CIFAR-100~\cite{krizhevsky2009learning} as rapid evaluation
surfaces and on ImageNet~\cite{russakovsky2015imagenet} as the primary benchmark where
per-layer distributional divergence is most pronounced at scale. Five backbone families
form a structured heterogeneity ladder: ResNet-18/50~\cite{he2016deep} represent
relatively uniform convolutional stacks at the low end; MobileNetV2~\cite{sandler2018mobilenetv2},
with its depthwise separable convolutions, introduces a wider inter-layer spread;
ConvNeXt~\cite{liu2022convnext} sits at the high end of CNN-family heterogeneity with
its large $7{\times}7$ depthwise kernels and inverted bottleneck design; and
ViT-S/16~\cite{dosovitskiy2021image} and Swin-T~\cite{liu2021swin}, where self-attention
matrices, projection heads, and feed-forward expansions coexist in every forward pass,
represent the most heterogeneous regime in our benchmark.

All baselines are reproduced under a unified W1/A32 regime (strict $\{-1,0,+1\}$
weights, full-precision activations); where a method's original precision setting
differs (such as W2/A2 for LSQ or W1/A1 for RTN and FATNN), the \textbf{Pub.\ W/A}
column in \cref{tab:resnet18_results,tab:imagenet_all} makes the discrepancy explicit.
The evaluated baselines are TWN~\cite{li2016ternary}, TTQ~\cite{zhu2017trained},
RTN~\cite{rtn2020}, MetaQuant~\cite{metaquant2019}, LSQ~\cite{esser2020learned}, and
FATNN~\cite{chen2021fatnn}.

\noindent\textbf{On the W1 label.} W1 here denotes \emph{ternary}, not binary, weights:
every quantized weight takes one of three values $\{-\alpha_l, 0, +\alpha_l\}$ with a
per-layer scale $\alpha_l$, which needs $\log_2 3 \approx 1.58$ bits per weight in the
information-theoretic limit. We keep the W1 label for the 1-bit weight budget it names,
following the convention of the ternary literature~\cite{li2016ternary,zhu2017trained};
methods whose published setting is genuinely binary (RTN, FATNN) are marked W1/A1 in the
\textbf{Pub.\ W/A} column.

\subsection{Implementation Details}
\label{sec:implementation}

Network weights $\boldsymbol{\theta}$ follow each backbone family's standard recipe:
SGD (Nesterov, momentum $0.9$) at learning rate $10^{-2}$ with weight decay
$5\times10^{-4}$ for the convolutional backbones (ResNet-18/50, MobileNetV2), and
AdamW~\cite{loshchilov2019decoupled} ($\beta = (0.9, 0.999)$) at learning rate $10^{-4}$
with weight decay $5\times10^{-2}$ for ConvNeXt, ViT-S/16 and Swin-T; weight decay is
never applied to biases or normalization parameters. Both use a cosine schedule with a
$3\%$ linear warmup and gradient-norm clipping at $1.0$, under \texttt{bfloat16}
autocast. Every ternary run starts from a full-precision checkpoint of the same backbone
and seed: on CIFAR, $15$ epochs of full-precision fine-tuning from ImageNet-1k weights
followed by $30$ ternary epochs at batch size $128$; on ImageNet, the pretrained
weights directly, followed by $10$ ternary epochs at batch size $256$. Augmentation is
standard and nothing more: random crop ($32{\times}32$, padding $4$) with horizontal
flips for CIFAR, random resized crop to $224{\times}224$ with horizontal flips for
ImageNet, and resize-$256$/center-crop-$224$ at evaluation. No knowledge distillation is
used. The hypernetwork $\boldsymbol{\phi}$ is optimized by a separate
Adam instance at learning rate $10^{-3}$ with no weight
decay and no schedule, taking one outer step every $K{=}5$ inner steps on a batch from
the held-out split ($10\%$ of the CIFAR training set, $10$ images per class for
ImageNet), which is disjoint from the training split and never used for model selection.
The regularization coefficients are fixed at $\lambda_1 = 10^{-4}$ and
$\lambda_2 = 10^{-3}$ across all backbones and datasets without per-architecture tuning.
Every baseline is reproduced under exactly this protocol (same initialization, data,
epochs, optimizer and schedule), using the authors' published weight quantizer where one
is available. CIFAR numbers are means over three seeds; ImageNet numbers are single-seed.
Experiments use PyTorch~\cite{paszke2019pytorch} with
\texttt{timm}~\cite{rw2019timm} backbones on one NVIDIA H100 (80\,GB) per run.
Code is available at
\url{https://github.com/MarwaMasese/Learning-Layer-Specific-Ternary-Thresholds-via-Hypernetwork-Meta-Optimization}.

\subsection{Results}
\label{sec:results}

\Cref{tab:resnet18_results} first establishes cross-dataset generalization on ResNet-18
before \cref{tab:imagenet_all} examines how gains scale with architectural heterogeneity across all backbones on ImageNet.

\begin{table}[t]
\centering
\caption{ResNet-18 top-1 accuracy (\%) under strict $\{-1,0,+1\}$ ternary constraints
across three datasets. All results reproduced under W1/A32. $\dagger$: TTQ uses learned
asymmetric scaling $\{-W_p, 0, +W_p\}$ with trained $W_p \neq 1$. RTN and FATNN
originally use W1/A1.}
\label{tab:resnet18_results}
\resizebox{0.85\columnwidth}{!}{%
\begin{tabular}{@{}llccc@{}}
\toprule
\textbf{Method} & \textbf{Pub.\ W/A} &
\textbf{CIFAR-10} & \textbf{CIFAR-100} & \textbf{ImageNet} \\
\midrule
Full-Precision & W32/A32 & 95.8 & 78.1 & 70.1 \\
\midrule
TWN~\cite{li2016ternary}       & W1/A32           & 88.4 & 65.2 & 61.8 \\
TTQ~\cite{zhu2017trained}      & W1$^\dagger$/A32 & 89.7 & 67.1 & 59.8 \\
RTN~\cite{rtn2020}             & W1/A1            & 90.8 & 69.2 & 61.4 \\
MetaQuant~\cite{metaquant2019} & W1/A32           & 91.2 & 70.1 & 62.3 \\
LSQ~\cite{esser2020learned}    & W2/A2            & 92.1 & 71.3 & 63.7 \\
FATNN~\cite{chen2021fatnn}     & W1/A1            & 91.8 & 70.8 & 63.2 \\
\midrule
\textbf{Ours} & \textbf{W1/A32} &
\textbf{93.9} & \textbf{72.4} & \textbf{67.4} \\
\textbf{vs.\ LSQ} & --- &
\textbf{+1.8} & \textbf{+1.1} & \textbf{+3.7} \\
\bottomrule
\end{tabular}}
\end{table}

On CIFAR-10, the leading baselines already exceed 91\% and the remaining headroom is
narrow; a gain of $+1.8\%$ over LSQ is modest but consistent across datasets, ruling
out the possibility that any gain is specific to a single benchmark. On CIFAR-100, where the 100-class objective amplifies the cost of mis-positioned thresholds, the gap is comparable at $+1.1\%$. ImageNet is where the mechanism becomes quantitatively
pronounced: our method reaches 67.4\% on ResNet-18, corresponding to $+3.7\%$ over LSQ
and $+5.6\%$ over TWN. The widening gap from CIFAR-10 to ImageNet is consistent with
the method's prediction: larger, more varied distributions produce greater inter-layer
spread, amplifying the cost of any static threshold.

The more stringent test comes from backbones with structurally different layer
compositions. \Cref{tab:imagenet_all} reports ImageNet top-1 accuracy across all five
backbone families, spanning the full heterogeneity ladder from uniform CNNs to
Transformer architectures.

\begin{table}[t]
\centering
\caption{ImageNet top-1 accuracy (\%) under strict $\{-1,0,+1\}$ ternary constraints
across all evaluated backbones. All results reproduced under W1/A32. Gains over LSQ
broadly increase with architectural heterogeneity, with MobileNetV2 a partial exception. $\dagger$: TTQ uses learned
asymmetric scaling. RTN and FATNN originally use W1/A1.}
\label{tab:imagenet_all}
\resizebox{\columnwidth}{!}{%
\begin{tabular}{llcccccc}
\toprule
\textbf{Method} & \textbf{Pub.\ W/A} &
\textbf{ResNet-18} & \textbf{ResNet-50} & \textbf{MobileNetV2} &
\textbf{ConvNeXt} & \textbf{ViT-S/16} & \textbf{Swin-T} \\
\midrule
Full-Precision        & W32/A32           & 70.1 & 76.1 & 72.0 & 82.1 & 79.8 & 81.3 \\
\midrule
TWN~\cite{li2016ternary}       & W1/A32           & 61.8 & 63.5 & 58.2 & 67.2 & 65.0 & 66.6 \\
TTQ~\cite{zhu2017trained}      & W1$^\dagger$/A32 & 59.8 & 65.0 & 59.7 & 68.9 & 66.7 & 68.3 \\
RTN~\cite{rtn2020}             & W1/A1            & 61.4 & 66.8 & 61.3 & 71.0 & 69.0 & 70.5 \\
MetaQuant~\cite{metaquant2019} & W1/A32           & 62.3 & 67.7 & 62.1 & 71.8 & 70.0 & 71.3 \\
LSQ~\cite{esser2020learned}    & W2/A2            & 63.7 & 69.0 & 63.4 & 73.4 & 71.6 & 73.0 \\
FATNN~\cite{chen2021fatnn}     & W1/A1            & 63.2 & 68.5 & 62.8 & 72.7 & 70.9 & 72.3 \\
\midrule
\textbf{Ours}     & \textbf{W1/A32} &
\textbf{67.4} & \textbf{72.8} & \textbf{65.7} & \textbf{78.3} &
\textbf{76.2} & \textbf{77.8} \\
\textbf{vs.\ LSQ} & --- &
\textbf{+3.7} & \textbf{+3.8} & \textbf{+2.3} & \textbf{+4.9} &
\textbf{+4.6} & \textbf{+4.8} \\
\bottomrule
\end{tabular}}
\end{table}

The gain trajectory broadly tracks the heterogeneity ordering: $+3.7\%$ and
$+3.8\%$ on the uniform CNN backbones, $+2.3\%$ on MobileNetV2, $+4.9\%$ on ConvNeXt,
and $+4.6$--$4.8\%$ on ViT-S/16 and Swin-T, where interleaved attention, projection,
and MLP layers create the largest distributional spread in our benchmark. MobileNetV2,
despite its depthwise separable convolutions, sits between the uniform CNN and the
ConvNeXt regime: its modest gain of $+2.3\%$ is consistent with its intermediate
position on the heterogeneity ladder. The gap to full precision narrows in step: on
ConvNeXt, the strongest static baseline falls $14.9\%$ below full precision, while our
method closes the gap to $3.8\%$, a compression of roughly $4\times$.

A practical concern with any auxiliary module is whether its overhead undermines the
resource savings it is meant to support. The hypernetwork's parameter count is below
0.3\% of backbone parameters across all evaluated architectures, with memory cost
ranging from $1.06\times$ to $1.10\times$ (\cref{tab:backbone_template}).
Counterintuitively, the largest and most heterogeneous backbones incur the lowest
relative overhead (because the fixed $4{,}610$-parameter hypernetwork is diluted by
their larger parameter counts), so the method becomes simultaneously more accurate and
proportionally cheaper as model complexity increases (\cref{fig:efficiency_overhead}).

\begin{table}[t]
\centering
\caption{Per-backbone efficiency on ImageNet under ternary constraints. Accuracy is
top-1 (\%). HN Overhead is the hypernetwork parameter count as a percentage of backbone
parameters. Mem.\ Cost is the ratio of total model memory with and without the
hypernetwork.}
\label{tab:backbone_template}
\resizebox{\columnwidth}{!}{%
\begin{tabular}{lccccc}
\toprule
\textbf{Backbone} & \textbf{Params} & \textbf{FLOPs} &
\textbf{Accuracy (\%)} & \textbf{HN Overhead} & \textbf{Mem.\ Cost} \\
\midrule
ResNet-18   & 11.7M & 1.8G & 67.4 & 0.08\% & 1.10$\times$ \\
ResNet-50   & 25.6M & 4.1G & 72.8 & 0.04\% & 1.07$\times$ \\
MobileNetV2 &  3.5M & 0.3G & 65.7 & 0.27\% & 1.08$\times$ \\
ConvNeXt    & 28.6M & 4.5G & 78.3 & 0.03\% & 1.06$\times$ \\
ViT-S/16    & 22.1M & 4.6G & 76.2 & 0.04\% & 1.09$\times$ \\
Swin-T      & 28.3M & 4.5G & 77.8 & 0.03\% & 1.08$\times$ \\
\bottomrule
\end{tabular}}
\end{table}

\input{sec/fig_efficiency}

\subsection{Ablation Study}
\label{sec:ablation}

To understand which components are load-bearing, we systematically remove or replace
each design choice on CIFAR-10/ResNet-18. \Cref{tab:comprehensive_ablation} organizes
results into four design groups corresponding to the decisions made in
\cref{sec:method}, and \cref{fig:ablation_study} visualizes them.
Within the capacity group, the baseline is always the full method with two hidden layers
of width 64 ($4 \to 64 \to 64 \to 2$), and each row varies exactly one dimension while
holding the others fixed.

\begin{table}[t]
\centering
\caption{Component ablations on CIFAR-10/ResNet-18. Top-1 accuracy (\%) is reported
for each configuration. Results are grouped by four design dimensions: bilevel
structure, statistical conditioning, hypernetwork capacity, and quantization design,
each corresponding to a design choice introduced in \cref{sec:method}. Capacity
variants hold all other design choices fixed and vary only the specified dimension.
All ablated variants underperform the full method, confirming that each design choice
is load-bearing.}
\label{tab:comprehensive_ablation}
\resizebox{\columnwidth}{!}{%
\begin{tabular}{lcc}
\toprule
\textbf{Configuration} & \textbf{Top-1 Accuracy (\%)} & \textbf{$\Delta$ vs Full} \\
\midrule
\textbf{Full Method} ($4 \to 64 \to 64 \to 2$) & \textbf{93.9} & \textbf{--} \\
\midrule
\textit{Bilevel structure} & & \\
\quad Trainable $\tau^{(l)}$ per layer, no HN (single-level) & 92.1 & $-1.8$ \\
\quad Hypernetwork, joint single-level optim.                 & 91.2 & $-2.7$ \\
\midrule
\textit{Statistical conditioning} & & \\
\quad w/o Gradient magnitude ($\gamma^{(l)}$) & 92.7 & $-1.2$ \\
\quad w/o Activation sparsity ($\rho^{(l)}$)  & 93.1 & $-0.8$ \\
\quad w/o Weight variance ($\sigma^{(l)}$)     & 92.4 & $-1.5$ \\
\quad Mean only ($\mu^{(l)}$)                  & 90.8 & $-3.1$ \\
\midrule
\textit{Hypernetwork capacity} & & \\
\quad Hidden width 32 ($4 \to 32 \to 32 \to 2$)            & 92.1 & $-1.8$ \\
\quad Hidden width 128 ($4 \to 128 \to 128 \to 2$)          & 93.7 & $-0.2$ \\
\quad One hidden layer ($4 \to 64 \to 2$)                   & 93.2 & $-0.7$ \\
\quad Three hidden layers ($4 \to 64 \to 64 \to 64 \to 2$)  & 93.8 & $-0.1$ \\
\midrule
\textit{Quantization design} & & \\
\quad Symmetric thresholds             & 92.5 & $-1.4$ \\
\quad Linear temperature decay         & 92.8 & $-1.1$ \\
\quad No temperature annealing         & 91.4 & $-2.5$ \\
\quad STE instead of $Q_{\text{soft}}$ & 90.6 & $-3.3$ \\
\bottomrule
\end{tabular}}
\end{table}

\input{sec/fig_ablation}

\noindent\textbf{Bilevel structure.} This group tests whether the outer-loop gradient is the
operative mechanism, as opposed to the mere presence of the hypernetwork. Replacing the
hypernetwork with directly-trainable per-layer threshold parameters in a single-level
objective costs $-1.8\%$, reflecting the loss of the inductive bias that layers with
similar weight distributions should produce similar thresholds. More revealing is the
joint single-level variant, which retains the full hypernetwork architecture but
collapses the inner/outer data split into a single gradient computation: accuracy drops
to 91.2\%, below even the per-layer trainable baseline. Without the outer loop
evaluating the policy on held-out data, the hypernetwork overfits the threshold
assignment to the current weight state: the meta-gradient, not the hypernetwork's
representational capacity, is what drives the accuracy gains.

\noindent\textbf{Statistical conditioning.} Weight variance $\sigma^{(l)}$ is the most
important single descriptor ($-1.5\%$ when removed): the primary discriminator between
layers with concentrated versus diffuse weight distributions. Gradient magnitude
$\gamma^{(l)}$ contributes $-1.2\%$, reflecting the hypernetwork's learned caution on
high-gradient layers where aggressive thresholds would destabilize training. Reducing
the input to mean only is the most damaging modification ($-3.1\%$): a policy
conditioned solely on $\mu^{(l)}$ cannot distinguish a concentrated-weight layer from a
diffuse one, because layers with equal means can have arbitrarily different variances.

\noindent\textbf{Hypernetwork capacity.} This group confirms that the two hidden layer design with width 64 is well-matched to the task. Halving the hidden width to 32 introduces a capacity bottleneck ($-1.8\%$) the policy cannot overcome, while doubling to 128 yields
no benefit ($-0.2\%$), indicating 64 units is sufficient to represent the mapping from
four statistics to two thresholds. Reducing to one hidden layer costs $-0.7\%$, while a
third hidden layer changes performance negligibly ($-0.1\%$), locating the two hidden
layer design at a sweet spot where further capacity investment yields diminishing returns.

\noindent\textbf{Quantization design.} Replacing $Q_{\text{soft}}$ with the STE is the
single most damaging modification ($-3.3\%$): the outer-loop policy gradient must
backpropagate through the quantizer across $K$ unrolled steps, and the STE's
constant-gradient approximation corrupts this signal, a failure mode specific to
bilevel meta-learning contexts. Removing temperature annealing entirely ($-2.5\%$) and
switching to linear decay ($-1.1\%$) each show independent contributions. Forcing
symmetric thresholds costs $-1.4\%$, directly quantifying the value of asymmetric
design for layers with non-zero mean weight distributions.

We additionally sweep the three bilevel hyperparameters
(smoothness weight $\lambda_1$, consistency weight $\lambda_2$, and inner-loop step
count $K$) independently on CIFAR-10/ResNet-18 (\cref{tab:hyperparam_sensitivity}).
Both regularization weights tolerate an order-of-magnitude variation in either
direction without leaving the 92.8--93.9\% range, confirming the method does not
require fine-grained tuning. The exception is $\lambda_2 = 10^{-2}$, which
over-penalizes genuine inter-layer distributional differences rather than just
discouraging threshold noise. The inner-loop step count $K{=}5$ represents a
practical sweet spot: $K{=}1$ is insufficient to produce an informative
meta-gradient, while $K{=}10$ yields no additional benefit. The same default
configuration carries across all architectures without per-backbone search,
consistent with the backbone-agnostic design of the hypernetwork.

\begin{table}[b]
\centering
\caption{Hyperparameter sensitivity on CIFAR-10/ResNet-18. Top-1 accuracy (\%) is
reported for each configuration. Each parameter is swept independently while the others
are held at their defaults (marked $\dagger$).}
\label{tab:hyperparam_sensitivity}
\resizebox{0.85\columnwidth}{!}{%
\begin{tabular}{lcccc}
\toprule
\textbf{Configuration} &
$\boldsymbol{\lambda_1}$ & $\boldsymbol{\lambda_2}$ & $\boldsymbol{K}$ &
\textbf{Top-1 (\%)} \\
\midrule
\multicolumn{5}{l}{\textit{Smoothness weight $\lambda_1$}} \\
\quad $\lambda_1 = 10^{-5}$                     & $10^{-5}$ & $10^{-3}$ & 5 & 93.2 \\
\quad $\lambda_1 = 10^{-4}$ (default$^\dagger$) & $10^{-4}$ & $10^{-3}$ & 5 & \textbf{93.9} \\
\quad $\lambda_1 = 10^{-3}$                     & $10^{-3}$ & $10^{-3}$ & 5 & 93.5 \\
\midrule
\multicolumn{5}{l}{\textit{Consistency weight $\lambda_2$}} \\
\quad $\lambda_2 = 10^{-4}$                     & $10^{-4}$ & $10^{-4}$ & 5 & 93.4 \\
\quad $\lambda_2 = 10^{-3}$ (default$^\dagger$) & $10^{-4}$ & $10^{-3}$ & 5 & \textbf{93.9} \\
\quad $\lambda_2 = 10^{-2}$                     & $10^{-4}$ & $10^{-2}$ & 5 & 92.8 \\
\midrule
\multicolumn{5}{l}{\textit{Inner loop step count $K$}} \\
\quad $K = 1$                     & $10^{-4}$ & $10^{-3}$ & 1  & 92.6 \\
\quad $K = 3$                     & $10^{-4}$ & $10^{-3}$ & 3  & 93.5 \\
\quad $K = 5$ (default$^\dagger$) & $10^{-4}$ & $10^{-3}$ & 5  & \textbf{93.9} \\
\quad $K = 10$                    & $10^{-4}$ & $10^{-3}$ & 10 & 93.8 \\
\bottomrule
\end{tabular}}
\end{table}

%% file: sec/fig_efficiency.tex
\begin{figure}[t]
\centering
\resizebox{\columnwidth}{!}{%
\begin{tikzpicture}[>=stealth, line join=round, font=\small]

\begin{scope}
  \node[font=\bfseries] at (3.0,6.4) {ImageNet Accuracy};

  \fill[baracc] (0,0.00) rectangle ({(67.4-60)*0.28},0.62);
  \fill[baracc] (0,1.00) rectangle ({(72.8-60)*0.28},1.62);
  \fill[baracc] (0,2.00) rectangle ({(65.7-60)*0.28},2.62);
  \fill[baracc] (0,3.00) rectangle ({(78.3-60)*0.28},3.62);
  \fill[baracc] (0,4.00) rectangle ({(76.2-60)*0.28},4.62);
  \fill[baracc] (0,5.00) rectangle ({(77.8-60)*0.28},5.62);

  \node[left]  at (-0.12,0.31) {ResNet-18};
  \node[left]  at (-0.12,1.31) {ResNet-50};
  \node[left]  at (-0.12,2.31) {MobileNetV2};
  \node[left]  at (-0.12,3.31) {ConvNeXt};
  \node[left]  at (-0.12,4.31) {ViT-S/16};
  \node[left]  at (-0.12,5.31) {Swin-T};
  \node[right,font=\scriptsize] at ({(67.4-60)*0.28+0.08},0.31) {67.4\%};
  \node[right,font=\scriptsize] at ({(72.8-60)*0.28+0.08},1.31) {72.8\%};
  \node[right,font=\scriptsize] at ({(65.7-60)*0.28+0.08},2.31) {65.7\%};
  \node[right,font=\scriptsize] at ({(78.3-60)*0.28+0.08},3.31) {78.3\%};
  \node[right,font=\scriptsize] at ({(76.2-60)*0.28+0.08},4.31) {76.2\%};
  \node[right,font=\scriptsize] at ({(77.8-60)*0.28+0.08},5.31) {77.8\%};

  \draw[thin] (0,-0.05) -- (0,5.95);
  \draw[thin] (0,-0.05) -- (6.4,-0.05);
  \foreach \tx/\tl in {0/60,1.4/65,2.8/70,4.2/75,5.6/80}{
    \draw[thin] (\tx,-0.05) -- (\tx,-0.15);
    \node[below,font=\scriptsize] at (\tx,-0.17) {\tl};}
  \node[font=\small,below] at (3.0,-0.7) {Top-1 Accuracy (\%)};
\end{scope}

\begin{scope}[shift={(11.5,0)}]
  \node[font=\bfseries] at (3.0,6.4) {Hypernetwork Memory Cost};

  \fill[barblue] (0,0.00) rectangle ({(1.10-1.00)*44},0.62);
  \fill[barblue] (0,1.00) rectangle ({(1.07-1.00)*44},1.62);
  \fill[barblue] (0,2.00) rectangle ({(1.08-1.00)*44},2.62);
  \fill[barblue] (0,3.00) rectangle ({(1.06-1.00)*44},3.62);
  \fill[barblue] (0,4.00) rectangle ({(1.09-1.00)*44},4.62);
  \fill[barblue] (0,5.00) rectangle ({(1.08-1.00)*44},5.62);

  \node[right,font=\scriptsize] at ({(1.10-1.00)*44+0.08},0.31) {$1.10\times$};
  \node[right,font=\scriptsize] at ({(1.07-1.00)*44+0.08},1.31) {$1.07\times$};
  \node[right,font=\scriptsize] at ({(1.08-1.00)*44+0.08},2.31) {$1.08\times$};
  \node[right,font=\scriptsize] at ({(1.06-1.00)*44+0.08},3.31) {$1.06\times$};
  \node[right,font=\scriptsize] at ({(1.09-1.00)*44+0.08},4.31) {$1.09\times$};
  \node[right,font=\scriptsize] at ({(1.08-1.00)*44+0.08},5.31) {$1.08\times$};

  \draw[thin] (0,-0.05) -- (0,5.95);
  \draw[thin] (0,-0.05) -- (5.8,-0.05);
  \foreach \tx/\tl in {0/1.00,1.76/1.04,3.52/1.08,5.28/1.12}{
    \draw[thin] (\tx,-0.05) -- (\tx,-0.15);
    \node[below,font=\scriptsize] at (\tx,-0.17) {\tl};}
  \node[font=\small,below] at (3.0,-0.7) {Memory Overhead ($\times$)};
\end{scope}

\end{tikzpicture}%
}
\caption{Per-backbone top-1 accuracy (\%) (left) and hypernetwork memory overhead
(right) under ternary constraints on ImageNet. Accuracy gains grow and relative
hypernetwork overhead stays at $1.06$--$1.10\times$ as backbone size increases, making
larger heterogeneous architectures the most favorable deployment target.}
\label{fig:efficiency_overhead}
\end{figure}
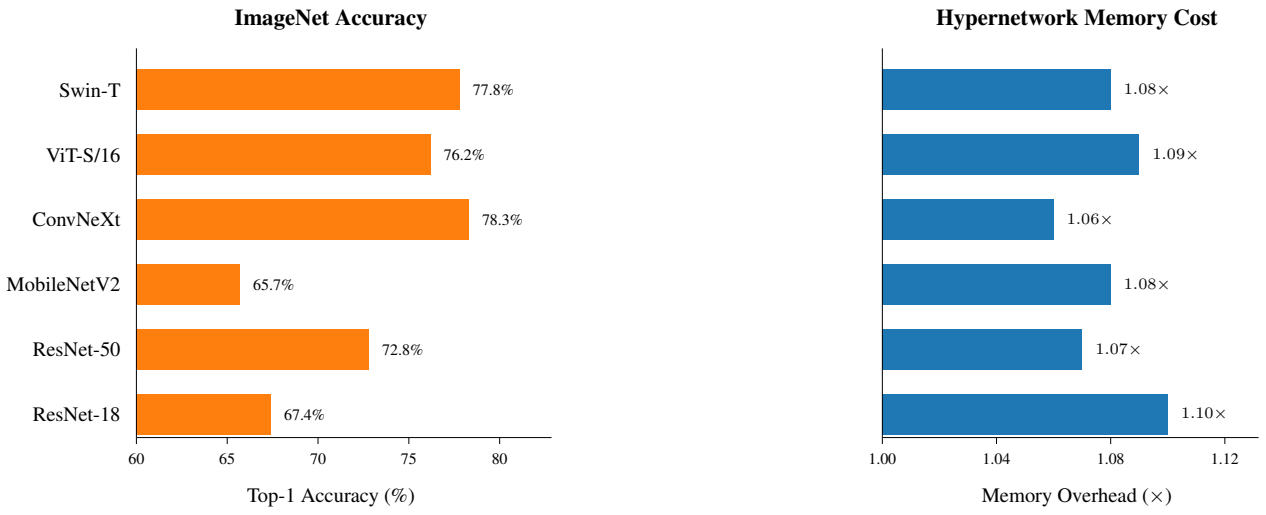

%% file: sec/fig_ablation.tex
\newcommand{\ablrow}[4]{%
  \fill[barblue] (0,{#1-0.3}) rectangle ({(#2-90)*1.15},{#1+0.3});
  \node[right,font=\scriptsize] at ({(#2-90)*1.15+0.12},#1) {#3};
  \node[left,font=\scriptsize] at (-0.15,#1) {#4};}

\newcommand{\ablhead}[2]{%
  \node[right,font=\scriptsize\itshape] at (-4.55,#1) {#2};}

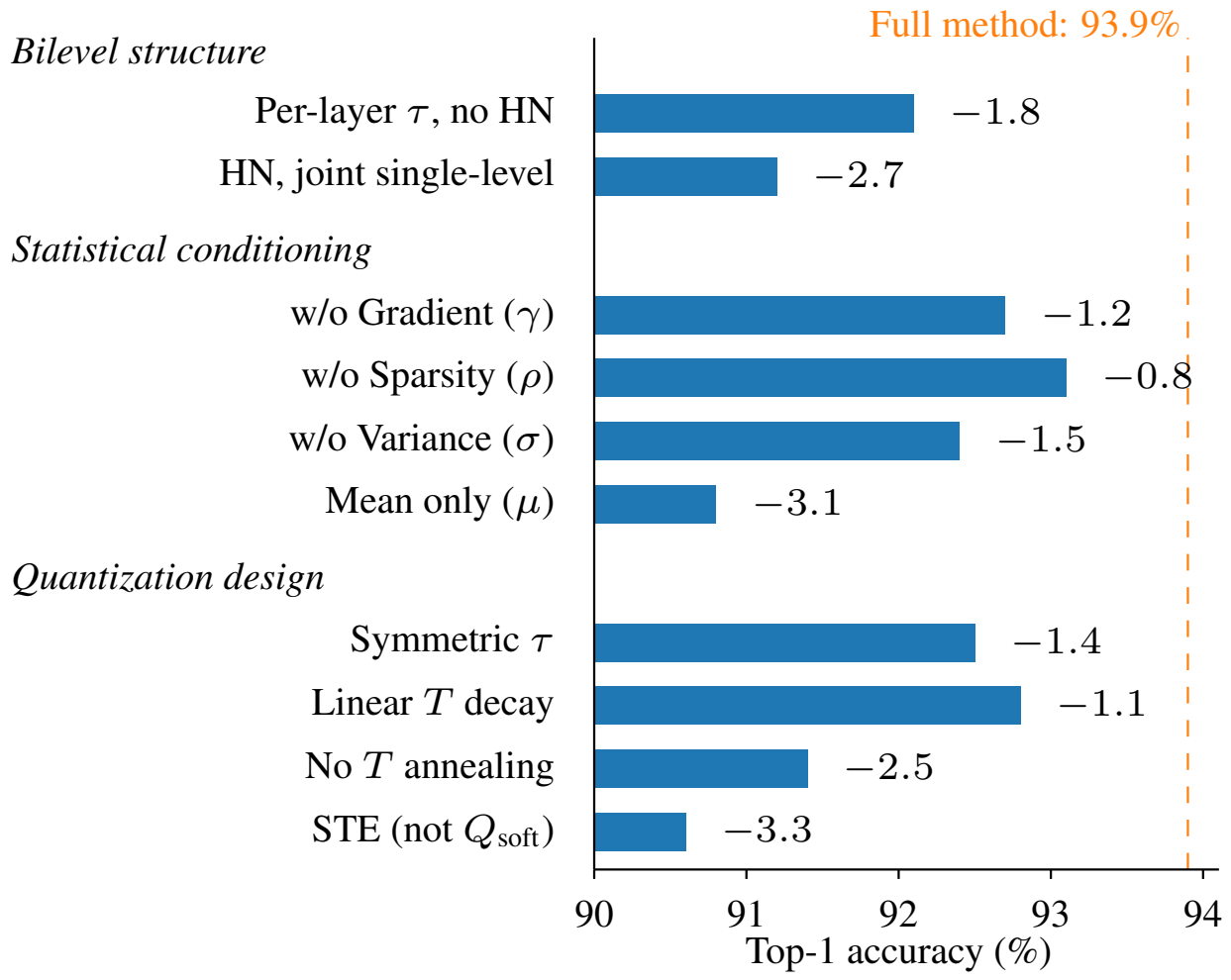
\begin{figure}[t]
\centering
\resizebox{\columnwidth}{!}{%
\begin{tikzpicture}[>=stealth, line join=round, x=0.84cm, y=0.40cm]

\draw[baracc,dashed,thin] ({(93.9-90)*1.15},-1.6) -- ({(93.9-90)*1.15},11.6);
\node[above left,font=\scriptsize,baracc,inner sep=1pt]
  at ({(93.9-90)*1.15},11.5) {Full method: 93.9\%};

\ablhead{11.4}{Bilevel structure}
\ablrow{10.4}{92.1}{$-1.8$}{Per-layer $\tau$, no HN}
\ablrow{9.4}{91.2}{$-2.7$}{HN, joint single-level}

\ablhead{8.2}{Statistical conditioning}
\ablrow{7.2}{92.7}{$-1.2$}{w/o Gradient ($\gamma$)}
\ablrow{6.2}{93.1}{$-0.8$}{w/o Sparsity ($\rho$)}
\ablrow{5.2}{92.4}{$-1.5$}{w/o Variance ($\sigma$)}
\ablrow{4.2}{90.8}{$-3.1$}{Mean only ($\mu$)}

\ablhead{3.0}{Quantization design}
\ablrow{2.0}{92.5}{$-1.4$}{Symmetric $\tau$}
\ablrow{1.0}{92.8}{$-1.1$}{Linear $T$ decay}
\ablrow{0.0}{91.4}{$-2.5$}{No $T$ annealing}
\ablrow{-1.0}{90.6}{$-3.3$}{STE (not $Q_{\text{soft}}$)}

\draw[thin] (0,-1.6) -- (0,11.6);
\draw[thin] (0,-1.6) -- (4.72,-1.6);
\foreach \v in {90,91,92,93,94}{
  \draw[thin] ({(\v-90)*1.15},-1.6) -- ({(\v-90)*1.15},-1.75);
  \node[below,font=\scriptsize] at ({(\v-90)*1.15},-1.78) {\v};}
\node[below,font=\scriptsize] at (2.3,-2.35) {Top-1 accuracy (\%)};

\end{tikzpicture}%
}
\caption{Component ablations on CIFAR-10/ResNet-18 for three of the four design
dimensions in \cref{tab:comprehensive_ablation}; the dashed line marks the full method
(93.9\%) and labels give the drop relative to it. Hypernetwork capacity variants, all
within $1.8\%$ of the full method, are reported in
\cref{tab:comprehensive_ablation} only.}
\label{fig:ablation_study}
\end{figure}

%% file: sec/5_conclusion.tex
\section{Discussion}

The experimental results are consistent with our central claim: the accuracy cost of
static ternary thresholds appears closely associated with the spread of
per-layer optimal thresholds, and a compact hypernetwork trained via bilevel
meta-optimization can reduce this cost efficiently. The gain pattern across architectures
on ImageNet is consistent with this mechanism. On the more uniform CNN
backbones ResNet-18 and ResNet-50, gains over the strongest baseline range from $+3.7\%$
to $+3.8\%$; on ConvNeXt, whose depthwise separable convolutions and large $7{\times}7$
receptive fields introduce substantially wider per-layer distributional variation, the
gain grows to $+4.9\%$; and on the Transformer architectures, where self-attention
matrices, projection heads, and feed-forward expansions coexist within a single forward
pass, gains reach $+4.6$--$4.8\%$. The method tends to perform better where the
heterogeneity argument predicts it should: architectures with greater inter-layer
distributional diversity tend to benefit more, and the magnitude of the benefit broadly
tracks that diversity across the six evaluated backbones (MobileNetV2 excepted).

The gap to full precision narrows in step with these gains. On ImageNet/ResNet-18, the
gap closes from $-8.3\%$ for the weakest static baseline to $-2.7\%$ for our method,
and from $-14.9\%$ to $-3.8\%$ on ImageNet/ConvNeXt, a $3$--$4\times$ compression of
the accuracy gap across architectures. A gap remains, reflecting the fundamental
information-theoretic bottleneck of restricting weights to three values, but the
trajectory is clear: each advance in the method's ability to place thresholds optimally
per layer reduces the residual gap, and the bilevel structure is the mechanism that makes
that placement possible at training time.

The ablations show that the gains come from the bilevel structure, not the
hypernetwork's capacity: replacing the hypernetwork with directly-trainable
per-layer thresholds costs only $-1.8\%$, while collapsing the inner/outer data
split to a single gradient loses $-2.7\%$, underperforming even the per-layer
baseline. The outer loop evaluating the policy on held-out data is what makes
the hypernetwork effective.

The method has three limitations worth stating precisely. Training memory scales as
$O(K{\cdot}|\boldsymbol{\theta}|)$ due to inner-loop unrolling; at $K{=}5$ this is
manageable, and gradient checkpointing~\cite{chen2016training} is available as a further
reduction. Wall-clock training time is approximately 30\% longer per epoch than
single-level QAT, a cost that can be reduced substantially by first-order meta-learning
approximations~\cite{nichol2018first} as a drop-in replacement for the bilevel unrolling.
Finally, the method addresses the weight-only setting: activations remain in full
precision, and extending threshold adaptation to them would require characterizing
per-layer activation distributions beyond the four statistics used here. This
distinction reflects the deliberate scope of the proposed approach, which focuses
on learning layer-specific weight thresholds while preserving the conventional
activation pathway. On deployment efficiency: the hypernetwork operates exclusively during training. At
inference, weights have already been ternarized to fixed ${-\alpha_l, 0,
+\alpha_l}$ values and standard ternary operations apply with no contribution
from the hypernetwork, so the memory reduction reported in \cref{tab:backbone_template}
translates directly to deployment efficiency without any inference-time latency
overhead. Consequently, the additional computational cost of threshold optimization
is confined to training and does not affect inference execution.

\section{Conclusion}

We presented a framework for ternary quantization in which a compact $4{,}610$-parameter
hypernetwork, trained via bilevel meta-optimization with a differentiable soft quantizer,
generates asymmetric, layer-specific thresholds conditioned on real-time per-layer
activation and gradient statistics. The accuracy cost of a static global threshold tends
to grow with architectural heterogeneity, a trend observed across the six evaluated
backbones. Across these backbones on CIFAR-10, CIFAR-100, and ImageNet, the method
achieves up to 93.9\%, 72.4\%, and 78.3\% top-1 accuracy under strict $\{-1,0,+1\}$
weight constraints, with gains over LSQ ranging from $+3.7\%$ on uniform CNNs to
$+4.9\%$ on ImageNet/ConvNeXt and $+4.8\%$ on Transformer backbones, compressing the
accuracy gap to full precision by $3$--$4\times$. Future work will extend threshold
adaptation to activations and explore post-training quantization settings.